\documentclass{article}

\usepackage{arxiv}

\usepackage[utf8]{inputenc}    
\usepackage[T1]{fontenc}       

\usepackage{amsmath,amsfonts,amssymb}
\usepackage{amsthm}
\usepackage{array}
\usepackage{booktabs}
\usepackage{graphicx}
\usepackage{url}
\usepackage{enumitem}
\usepackage{algorithm}
\usepackage{algpseudocode}
\usepackage{pifont}
\usepackage{tikz}
\usetikzlibrary{arrows.meta, positioning, calc}
\usepackage{xcolor}
\usepackage{cite}
\usepackage{lettrine}          
\usepackage{hyperref}          

\theoremstyle{definition}
\newtheorem{definition}{Definition}

\newcommand{\yes}{\ding{51}}   
\newcommand{\no}{\ding{55}}    
\newcommand{\Vb}{V_b}
\newcommand{\VV}{V_2}
\newcommand{\N}{\mathbb{N}}
\newcommand{\Zb}{\mathbb{Z}_b}

\tikzset{
  wordnode/.style={draw=black, thick, rounded corners=3pt, fill=blue!8,
    minimum width=1.15cm, minimum height=0.6cm, font=\ttfamily\small, inner sep=2pt},
  emptynode/.style={wordnode, fill=gray!12},
  stepnode/.style={draw=black, thick, rounded corners=3pt, fill=blue!8,
    minimum width=2.0cm, minimum height=0.7cm, font=\small, inner sep=4pt},
  subEdge/.style={-{Stealth[scale=1.0]}, blue!55!black, thick},
  insEdge/.style={-{Stealth[scale=1.1]}, red!70!black, thick, dashed},
  nlabel/.style={font=\scriptsize, text=black!70},
  blabel/.style={font=\footnotesize, text=black!70}
}

\title{A variable-length Gray encoding of unbounded integers with a tuned base for evolutionary algorithms}

\author{
	\href{https://orcid.org/0000-0001-8231-5687}{\includegraphics[scale=0.06]{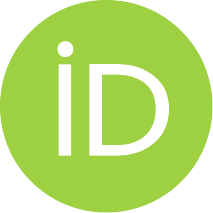}\hspace{1mm}Ezequiel L\'opez-Rubio} \\
	Department of Computer Languages and Computer Science \\
	University of M\'alaga \\
	Bulevar Louis Pasteur 35, 29071 M\'alaga, Spain \\
	and ITIS Software, University of M\'alaga \\
	C/ Arquitecto Francisco Pe\~nalosa 18, 29010 M\'alaga, Spain \\
	\texttt{ezeqlr@lcc.uma.es} \\
	\And
	\href{https://orcid.org/0009-0001-2178-4647}{\includegraphics[scale=0.06]{orcid.pdf}\hspace{1mm}Mario Pascual Gonz\'alez} \\
	Department of Computer Languages and Computer Science \\
	University of M\'alaga \\
	Bulevar Louis Pasteur 35, 29071 M\'alaga, Spain \\
	\texttt{mpascual@uma.es} \\
}

\date{}

\renewcommand{\shorttitle}{A variable-length Gray encoding of unbounded integers for evolutionary algorithms}

\hypersetup{
hidelinks,
pdftitle={A variable-length Gray encoding of unbounded integers with a tuned base for evolutionary algorithms},
pdfauthor={Ezequiel L\'opez-Rubio, Mario Pascual Gonz\'alez},
pdfkeywords={Gray code, variable-length representation, integer optimization, evolutionary algorithms, genetic algorithms},
}

\begin{document}
\maketitle
\begin{abstract}
Natural-number variables without a known upper bound force binary evolutionary algorithms (EAs) to fix a word length. We propose $\Vb$, a variable-length Gray encoding of the natural numbers in base $b$, as a genotype that needs no range. $\Vb$ lists all finite base-$b$ strings by length and orders the strings of each length along a modular Gray code whose leading digit is incremented. The result is a bijection between the natural numbers and all finite base-$b$ strings in which consecutive integers are one edit apart, even across length changes. We describe the encoding and its linear-time encoding and decoding algorithms, a mutation operator that substitutes, inserts and deletes digits, and a crossover operator that aligns strings of different lengths. We also explain how to use them inside a (1+1)~EA, a fast (1+1)~EA with heavy-tailed mutation and a genetic algorithm. The base controls the trade-off between short strings and fine steps, and we treat it as a parameter that is tuned with the other parameters of the algorithm.
\end{abstract}


\section{Introduction}
\label{sec:intro}

\lettrine[lines=2]{D}{ecision} variables that are natural numbers without a known upper bound are common in practice. Examples are the multiplier of a replenishment cycle, the number of servers at a station, the number of times a cutting pattern is used, or the quantity of an item in a knapsack. An evolutionary algorithm (EA) can handle such variables in two ways. It can work on the integers directly, with mutation operators that add random steps~\cite{rudolph1994,doerr2018multivalued} or with integer handling inside the covariance matrix adaptation evolution strategy (CMA-ES)~\cite{hansen2011mixed,hamano2022}. Or it can encode every variable as a string and apply discrete variation operators~\cite{rothlauf2006}. This paper concerns the second route, which is the natural one when the variables are part of a larger discrete genome or when the operators of an existing EA must be reused.

A fixed word length has two costs in this setting. A word that is too short cannot represent the optimum. A word that is long represents every small value with many leading zeros, so that a random bit flip changes the value by a large factor with high probability. Gray coding removes the Hamming cliffs of standard binary coding~\cite{caruana1988}, and its effect on search has been studied in detail~\cite{whitley1999,rowe2004,chakraborty2003}, but it does not remove the dependence on the word length. The variable-length encodings used so far in EAs are integer codes of data compression, namely the Elias~$\gamma$ and~$\delta$ codes~\cite{elias1975}, the Levenshtein code and the Golomb and Rice codes~\cite{golomb1966,rice1979}, which Panfilov, Bazanova and Sopov~\cite{panfilov2013} used as genotypes of a genetic algorithm. They are prefix-free, so most bit strings are not codewords, and a mutation of the length prefix changes the decoded value drastically.

\begin{figure}[!t]
\centering
\begin{tikzpicture}[x=1.72cm,y=1.35cm]
  \node[emptynode] (n0) at (0,0) {$\varepsilon$};
  \foreach \w/\n/\x in {1/1/0,0/2/1} \node[wordnode] (n\n) at (\x,-1) {\w};
  \foreach \w/\n/\x in {10/3/0,11/4/1,01/5/2,00/6/3} \node[wordnode] (n\n) at (\x,-2) {\w};
  \foreach \w/\n/\x in {100/7/0,101/8/1,111/9/2,110/10/3,010/11/4,011/12/5,001/13/6,000/14/7}
    \node[wordnode] (n\n) at (\x,-3) {\w};
  \node[wordnode] (n15) at (0,-4) {1000};
  \node (dots) at (1,-4) {$\cdots$};
  \foreach \n in {0,...,15} \node[nlabel, anchor=south west, inner sep=1pt] at (n\n.north west) {\n};
  \foreach \a/\b in {1/2,3/4,4/5,5/6,7/8,8/9,9/10,10/11,11/12,12/13,13/14} \draw[subEdge] (n\a) -- (n\b);
  \draw[subEdge] (n15) -- (dots);
  \draw[insEdge] (n0) -- (n1);
  \draw[insEdge] (n2.south) -- ++(0,-0.22) -| ($(n3.north)+(0.2,0)$);
  \draw[insEdge] (n6.south) -- ++(0,-0.22) -| ($(n7.north)+(0.2,0)$);
  \draw[insEdge] (n14.south) -- ++(0,-0.22) -| ($(n15.north)+(0.2,0)$);
  \foreach \k in {0,...,4} \node[blabel, anchor=east] at (-0.55,-\k) {$k=\k$};
  \draw[subEdge] (4.2,0) -- ++(0.6,0) node[right, black, font=\footnotesize] {substitution of one digit};
  \draw[insEdge] (4.2,-0.4) -- ++(0.6,0) node[right, black, font=\footnotesize] {insertion of a leading one};
\end{tikzpicture}
\caption{The encoding $\Vb$ for $b=2$. Row $k$ holds the block of all strings of length $k$, and the small number above each codeword is the encoded value $n$. Each arrow joins the codewords of $n$ and $n+1$, which are always one edit apart. Inside a block one digit is substituted. From the last string $0^k$ of a block to the first string $1\,0^k$ of the next one, a leading one is inserted.}
\label{fig:walk}
\end{figure}
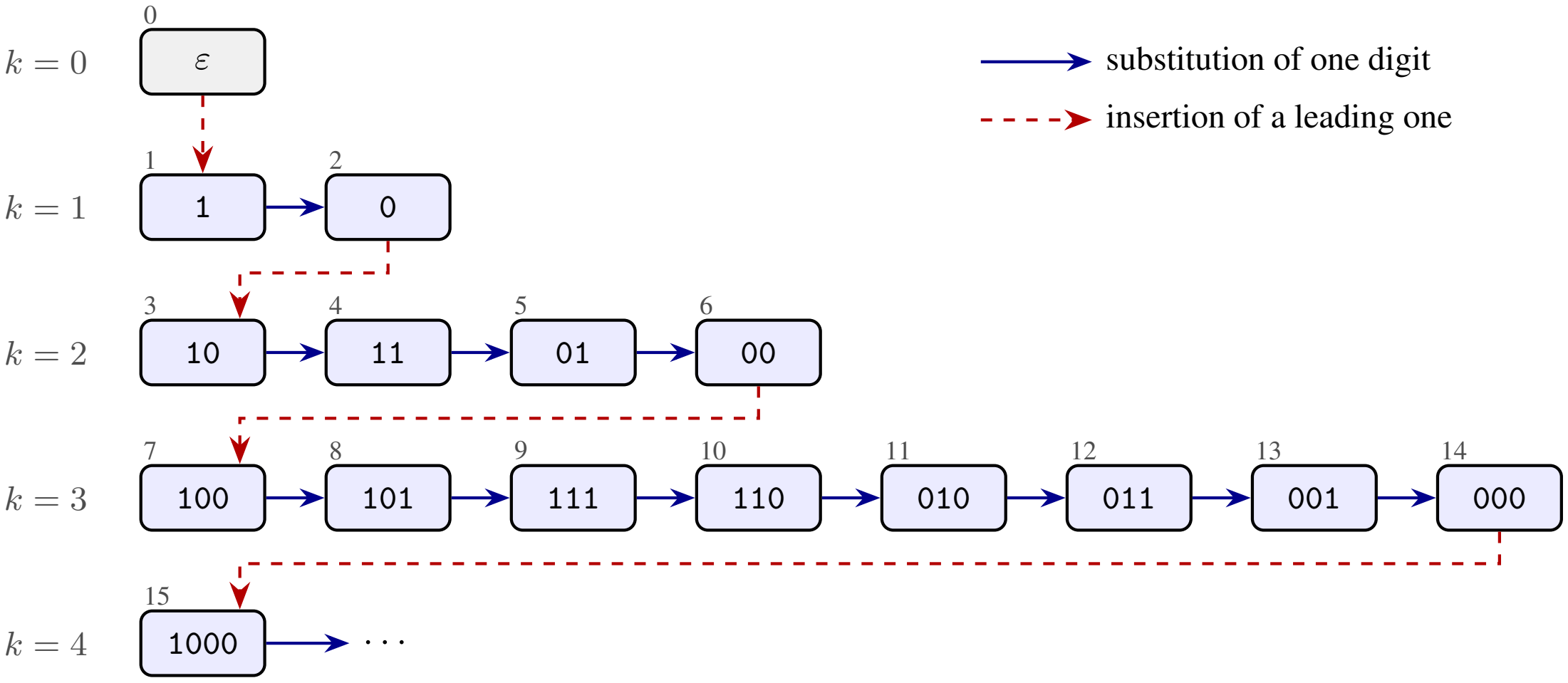

We propose $\Vb$, a variable-length Gray encoding of the natural numbers in base $b$, to close this gap. $\Vb$ orders all finite strings over the digits $\{0,\dots,b-1\}$ by length and lists the strings of each length along the modular $b$-ary Gray code, with the leading digit incremented modulo $b$. It is a bijection between $\N$ and the set of all finite digit strings, and the length of a codeword grows as $\log_b n$. The codewords of consecutive integers are always one edit apart. This edit is the substitution of a single digit when both codewords have the same length, and the insertion of a leading one when the length grows (Figure~\ref{fig:walk}).

This family of codes was introduced as combinatorial objects in~\cite{lopezrubio2026vlgray}, where these properties are proved. This paper proposes it as a genotype for EAs and describes the complete method:
\begin{itemize}
\item the requirements that a genotype for unbounded natural numbers should satisfy (Section~\ref{sec:requirements});
\item the encoding $\Vb$, with its encoding and decoding algorithms (Section~\ref{sec:encoding});
\item the mutation and crossover operators that act on its strings (Section~\ref{sec:operators});
\item the role of the base, which we tune with the other parameters (Section~\ref{sec:base});
\item the use of $\Vb$ inside three EAs (Section~\ref{sec:algorithms}).
\end{itemize}
The paper is limited to the description of the method. A theoretical analysis of the search on $\Vb$ and an experimental evaluation are outside its scope.

\section{Related work}
\label{sec:related}

\paragraph{Binary and Gray representations}
The choice between binary and Gray coding has been studied since the early days of genetic algorithms. Caruana and Schaffer~\cite{caruana1988} argued that Gray coding removes the Hamming cliffs between consecutive integers. Whitley~\cite{whitley1999} proved that reflected Gray coding induces fewer local optima in total than binary coding over all functions, once the special class with the maximum possible number of optima is set aside. Rowe et al.~\cite{rowe2004} analysed the properties of Gray codes and their neighbourhood structure in detail. Rothlauf~\cite{rothlauf2006} framed these results in terms of locality and redundancy. These results concern words of a fixed length, almost always over a binary alphabet, so they leave open the case that concerns us, in which the length varies and the base is tuned.

\paragraph{Variable-length integer codes}
For a single natural number, the classic variable-length codes come from data compression. They include the universal codes of Elias~\cite{elias1975} and the codes of Golomb~\cite{golomb1966} and Rice~\cite{rice1979}. Panfilov et al.~\cite{panfilov2013} used Elias, Levenshtein, Golomb and Rice codes as genotypes of a genetic algorithm. Gray codes for combinatorial objects other than fixed-length binary words are surveyed in~\cite{savage1997}, and $b$-ary Gray codes in~\cite{knuth2011}. The code $\Vb$ belongs to this tradition. Its combinatorial class is the set of all finite strings over $b$ digits, and its elementary change is a single edit operation~\cite{levenshtein1966} instead of a digit change~\cite{lopezrubio2026vlgray}. To our knowledge, no variable-length representation with Gray locality has been proposed for EAs.

\paragraph{Integer optimization without encodings}
Rudolph~\cite{rudolph1994} derived a maximum-entropy mutation distribution for unbounded integer search spaces. Doerr, Doerr and K\"otzing~\cite{doerr2018multivalued} analysed static and self-adjusting mutation strengths for multi-valued variables with a bounded range. Doerr, Krejca and Rudolph~\cite{doerr2025unbounded} recently analysed multi-objective evolutionary algorithms on unbounded integer spaces. For mixed-integer black-box problems, CMA-ES can be extended with integer handling~\cite{hansen2011mixed,hamano2022}. These methods need no genotype, and they are the alternative when the problem has no other discrete variables and no string operators have to be reused.

\section{Requirements for the genotype}
\label{sec:requirements}

The base is an integer $b\geq2$, and $\Zb=\{0,1,\dots,b-1\}$ is the set of digits. The set of all finite strings over $\Zb$ is written $\Zb^*$, and it includes the empty string $\varepsilon$. An encoding maps a string to a natural number. A genome of a problem with $d$ variables is a sequence of $d$ such strings, one per variable, each with its own length. The length of a string $s$ is written $|s|$. The digits of a string of length $k$ are written $s_{k-1}\dots s_1s_0$, so $s_{k-1}$ is the leading digit, and we call $i$ the \emph{position} of the digit $s_i$. The string of $k$ zeros is written $0^k$. The Levenshtein (edit) distance between two strings is the least number of single-digit substitutions, insertions and deletions that turn one into the other~\cite{levenshtein1966}.

A representation for natural numbers without a known bound should satisfy five requirements. The first four concern the search, and the fifth the cost.
\begin{description}[leftmargin=1.5em]
\item[Unbounded range.] Every natural number has a codeword, and no word length is fixed before the search.
\item[Completeness.] Every string that a variation operator can produce is the codeword of some number, so no repair or penalty is needed. A representation is \emph{bijective} if, in addition, every number has exactly one codeword, so that there is no redundancy~\cite{rothlauf2006}.
\item[Locality, including length changes.] Consecutive integers have codewords at edit distance one, also when the number of digits changes. The smallest change of the phenotype is then always available as the smallest change of the genotype.
\item[Scale adaptation.] The length of a codeword grows with the logarithm of the value. A mutation then acts at scales relative to the current value, and small and large variables coexist in one genome without padding.
\item[Efficiency.] Encoding and decoding take time linear in the length of the codeword, or better.
\end{description}

Table~\ref{tab:properties} compares the usual encodings of natural numbers with $\Vb$ in terms of the first four requirements. All of them are efficient. Fixed-length Gray coding is local, but its range is bounded. Bijective numeration, which lists the strings of each length in plain base-$b$ order, is unbounded and complete, but it is not local. For instance, the binary strings of three digits run from 000 to 111, so that the middle step from 011 to 100 changes every digit. To our knowledge, $\Vb$ is the first representation for EAs that satisfies all five requirements without redundancy.

\begin{table}[!t]
\centering
\caption{Properties of encodings of the natural numbers. A tick (\protect\yes) means that the encoding has the property and a cross (\protect\no) that it lacks it.}
\label{tab:properties}
\small
\begin{tabular}{@{}lccccc@{}}
\toprule
Encoding & Unbounded & Complete & Bijective & Local & Scale adaptation \\
\midrule
Fixed-length binary & \no & \yes & \yes$^{a}$ & \no & \no \\
Fixed-length Gray & \no & \yes & \yes$^{a}$ & \yes$^{a}$ & \no \\
Elias $\gamma$, Elias $\delta$ and Levenshtein codes & \yes & \no & \no & \no & \yes \\
Bijective base-$b$ numeration & \yes & \yes & \yes & \no & \yes \\
$\Vb$ (proposed) & \yes & \yes & \yes & \yes & \yes \\
\bottomrule
\end{tabular}

\smallskip{\footnotesize $^{a}$Only for values below $2^w$, where $w$ is the word length.\par}
\end{table}

\section{The encoding $V_b$}
\label{sec:encoding}

The definition combines two ingredients, a Gray code for words of a fixed length and a partition of the natural numbers into blocks of equal codeword length.

\subsection{Modular $b$-ary Gray code}

A Gray code orders the words of a fixed length so that consecutive words differ in one digit. For a word length $w\geq1$ and $0\leq m<b^w$, let $a_{w-1}\dots a_0$ be the base-$b$ digits of $m$. The $w$-digit modular $b$-ary Gray code of $m$ is the word $G(m,w)=\gamma_{w-1}\dots\gamma_0$ with
\begin{equation}
\gamma_{w-1}=a_{w-1},\qquad \gamma_i=(a_i-a_{i+1})\bmod b\quad(0\leq i\leq w-2).
\label{eq:gray}
\end{equation}
The leading digit is thus copied, and every other digit is replaced by its difference with the next more significant digit. The code is inverted by $a_{w-1}=\gamma_{w-1}$ and $a_i=(\gamma_i+a_{i+1})\bmod b$. For $b=2$, $G(m,w)$ is the reflected binary Gray code $m\oplus\lfloor m/2\rfloor$. We use the modular code rather than the reflected $b$-ary code because its first word is $0^w$ and its last word is $(b-1)\,0^{w-1}$ for every base~\cite{knuth2011}. This allows consecutive length blocks to be joined by one insertion~\cite{lopezrubio2026vlgray}.

\subsection{Length blocks and definition}

The idea of $\Vb$ is to list all strings by length, as in bijective numeration, and to order the strings of each length along a Gray code. Block $k$ contains the $b^k$ strings of length $k$ and starts at
\begin{equation}
N_k = \sum_{i=0}^{k-1}b^i=\frac{b^k-1}{b-1},\qquad N_{k+1}=bN_k+1 .
\label{eq:blocks}
\end{equation}
Every $n\in\N$ therefore lies in exactly one block. Its block index is the unique $k$ with $N_k\leq n<N_{k+1}$, namely $k=\lfloor\log_b((b-1)n+1)\rfloor$. Its position inside the block is the offset $r=n-N_k\in\{0,\dots,b^k-1\}$. The codeword of $n$ is the Gray word of its offset, with one change in the leading digit.

\begin{definition}[$\Vb$]
\label{def:vb}
For $n\geq1$ with block index $k$ and offset $r$, the codeword of $n$ is the $k$-digit string
\begin{equation}
\Vb(n)=\widehat{G(r,k)},
\end{equation}
where $\widehat{w}$ is the word $w$ with its leading digit incremented modulo $b$. The codeword of zero is the empty string, $\Vb(0)=\varepsilon$. A string $s$ of length $k\geq1$ is decoded by undoing the increment, inverting~\eqref{eq:gray} and adding $N_k$, and $\Vb^{-1}(\varepsilon)=0$.
\end{definition}

The leading increment fixes the two ends of each block. It sends the first word of block $k$ to $\Vb(N_k)=1\,0^{k-1}$ and the last word to $\Vb(N_{k+1}-1)=0^k$. The next block starts at $\Vb(N_{k+1})=1\,0^k$, so the step between the two blocks is the insertion of a leading one.

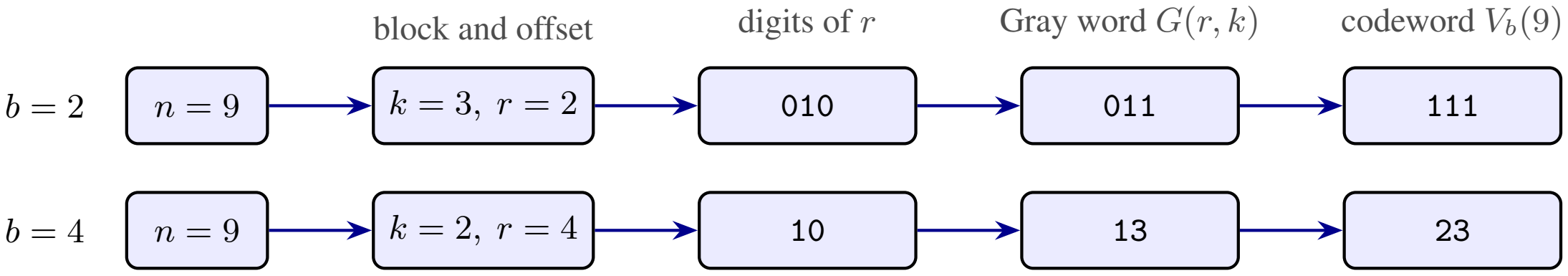
\begin{figure}[!t]
\centering
\begin{tikzpicture}[node distance=0.95cm]
  \foreach \y/\base/\k/\r/\dig/\gr/\cw [count=\j] in {0/2/3/2/010/011/111, -1.15/4/2/4/10/13/23} {
    \node[stepnode, minimum width=1.3cm] (a\j) at (0,\y) {$n=9$};
    \node[stepnode, right=of a\j] (b\j) {$k=\k,\ r=\r$};
    \node[stepnode, right=of b\j] (c\j) {\texttt{\dig}};
    \node[stepnode, right=of c\j] (d\j) {\texttt{\gr}};
    \node[stepnode, right=of d\j] (e\j) {\texttt{\cw}};
    \node[left=0.25cm of a\j, font=\small] {$b=\base$};
    \foreach \u/\v in {a/b,b/c,c/d,d/e} \draw[subEdge] (\u\j) -- (\v\j);
  }
  \node[above=0.12cm of b1, blabel] {block and offset};
  \node[above=0.12cm of c1, blabel] {digits of $r$};
  \node[above=0.12cm of d1, blabel] {Gray word $G(r,k)$};
  \node[above=0.12cm of e1, blabel] {codeword $\Vb(9)$};
\end{tikzpicture}
\caption{The steps of the encoding for $n=9$ with $b=2$ and $b=4$. The last step increments the leading digit modulo $b$. Decoding follows the arrows in the opposite direction.}
\label{fig:example}
\end{figure}

As an example, we encode $n=9$ in two bases (Figure~\ref{fig:example}). With $b=2$, the value lies in block $k=3$, which starts at $N_3=7$, so its offset is $r=2$. The Gray word of the offset is $G(2,3)=011$, and the leading increment gives $\VV(9)=111$. With $b=4$, the value lies in block $k=2$, which starts at $N_2=5$, so its offset is $r=4=(10)_4$. The Gray word is now $G(4,2)=13$, and the leading increment gives $V_4(9)=23$. Table~\ref{tab:codewords} lists the first codewords for $b=2$, $b=4$ and $b=16$.

\begin{table}[!t]
\centering
\caption{Codewords of the first natural numbers under $\Vb$ for three bases. The digits of $V_{16}$ are written in hexadecimal. The blocks of $V_2$ start at 1, 3, 7 and 15, those of $V_4$ at 1, 5 and 21, and those of $V_{16}$ at 1 and 17.}
\label{tab:codewords}
\small
\begin{tabular}{@{}rlll@{\hspace{2.5em}}rlll@{\hspace{2.5em}}rlll@{}}
\toprule
$n$ & $V_2$ & $V_4$ & $V_{16}$ & $n$ & $V_2$ & $V_4$ & $V_{16}$ & $n$ & $V_2$ & $V_4$ & $V_{16}$ \\
\midrule
0 & $\varepsilon$ & $\varepsilon$ & $\varepsilon$ & 8 & \texttt{101} & \texttt{13} & \texttt{8} & 16 & \texttt{1001} & \texttt{31} & \texttt{0} \\
1 & \texttt{1} & \texttt{1} & \texttt{1} & 9 & \texttt{111} & \texttt{23} & \texttt{9} & 17 & \texttt{1011} & \texttt{01} & \texttt{10} \\
2 & \texttt{0} & \texttt{2} & \texttt{2} & 10 & \texttt{110} & \texttt{20} & \texttt{a} & 18 & \texttt{1010} & \texttt{02} & \texttt{11} \\
3 & \texttt{10} & \texttt{3} & \texttt{3} & 11 & \texttt{010} & \texttt{21} & \texttt{b} & 19 & \texttt{1110} & \texttt{03} & \texttt{12} \\
4 & \texttt{11} & \texttt{0} & \texttt{4} & 12 & \texttt{011} & \texttt{22} & \texttt{c} & 20 & \texttt{1111} & \texttt{00} & \texttt{13} \\
5 & \texttt{01} & \texttt{10} & \texttt{5} & 13 & \texttt{001} & \texttt{32} & \texttt{d} & 21 & \texttt{1101} & \texttt{100} & \texttt{14} \\
6 & \texttt{00} & \texttt{11} & \texttt{6} & 14 & \texttt{000} & \texttt{33} & \texttt{e} & 22 & \texttt{1100} & \texttt{101} & \texttt{15} \\
7 & \texttt{100} & \texttt{12} & \texttt{7} & 15 & \texttt{1000} & \texttt{30} & \texttt{f} & 23 & \texttt{0100} & \texttt{102} & \texttt{16} \\
\bottomrule
\end{tabular}
\end{table}

\subsection{Properties of the code}

The following properties hold for every base and are proved in~\cite{lopezrubio2026vlgray}. $\Vb$ is a bijection from $\N$ onto $\Zb^*$, so every string that a variation operator produces is a valid genotype and there is no redundancy. The codewords of $n$ and $n+1$ are at edit distance one for every $n$, also at the boundaries where the number of digits changes, so $\Vb$ is a Gray code under edit operations. The length of the codeword of $n$ is $\lfloor\log_b((b-1)n+1)\rfloor$, which grows with the logarithm of the value. For $b=2$, $\VV(n)$ is the reflected Gray code of $n+1$ with its leading zeros and then its leading one removed.

\subsection{Encoding and decoding algorithms}

Algorithms~\ref{alg:vbenc} and~\ref{alg:vbdec} encode and decode $\Vb$. Both make one pass over the $k$ digits, so they take $O(k)$ digit operations and meet the efficiency requirement. An EA needs the encoder only to write its initial population, because the search acts on the strings, and it needs the decoder once per variable in each fitness evaluation.

\begin{algorithm}[!t]
\caption{Encoding with $\Vb$.}
\label{alg:vbenc}
\begin{algorithmic}[1]
\Require base $b\geq2$, $n\in\N$
\Ensure the codeword $s_{k-1}\dots s_0$ and its length $k$
\State $k\gets0$; $N\gets0$; $p\gets1$
\While{$N+p\leq n$}
  \State $N\gets N+p$; $p\gets bp$; $k\gets k+1$
\EndWhile \Comment{now $N=N_k\leq n<N_{k+1}$}
\If{$k=0$} \Return $(\varepsilon,0)$ \EndIf
\State $a_{k-1}\dots a_0\gets$ base-$b$ digits of $r=n-N$, padded to $k$ digits
\State $s_{k-1}\gets(a_{k-1}+1)\bmod b$ \Comment{Gray digit with the leading increment}
\For{$i=k-2$ \textbf{down to} $0$}
  \State $s_i\gets(a_i-a_{i+1})\bmod b$
\EndFor
\State \Return $(s_{k-1}\dots s_0,k)$
\end{algorithmic}
\end{algorithm}

\begin{algorithm}[!t]
\caption{Decoding with $\Vb$.}
\label{alg:vbdec}
\begin{algorithmic}[1]
\Require base $b\geq2$, a string $s_{k-1}\dots s_0$ over $\Zb$
\Ensure $n=\Vb^{-1}(s)$
\If{$k=0$} \Return $0$ \EndIf
\State $a\gets(s_{k-1}-1)\bmod b$; $r\gets a$ \Comment{undo the leading increment}
\For{$i=k-2$ \textbf{down to} $0$}
  \State $a\gets(s_i+a)\bmod b$; $r\gets br+a$ \Comment{inverse Gray code, most significant first}
\EndFor
\State \Return $(b^k-1)/(b-1)+r$
\end{algorithmic}
\end{algorithm}

For $b=2$, the Gray step and its inverse can also be done with machine-word operations. The Gray step is $r\oplus\lfloor r/2\rfloor$, and its inverse is a prefix xor that takes $\lceil\log_2 k\rceil$ shift-and-xor steps. The leading increment is a flip of the leading bit.

Our implementation stores a codeword as an array of digits together with its length. The code itself has no maximum length, but decoded values must fit the integer type of the program. With 64-bit unsigned integers, we limit the length of a string to the largest $k$ for which the whole block $k$ decodes below $2^{64}-1$. This limit is 63 digits for $b=2$, 31 for $b=4$, 21 for $b=8$, 15 for $b=16$ and 12 for $b=32$.

\section{Variation operators}
\label{sec:operators}

We use $\Vb$ with operators that edit strings, so that the length of each variable evolves together with its digits.

\subsection{Mutation}

One \emph{edit} picks a variable uniformly at random and applies one of three operations to its string.
\begin{itemize}
\item A \emph{substitution} replaces a uniformly chosen digit by another digit.
\item An \emph{insertion} places a uniform random digit at a uniformly chosen place of the string, the two ends included.
\item A \emph{deletion} removes a uniformly chosen digit.
\end{itemize}
The operations are chosen with probabilities proportional to the weights $p_{\mathrm{sub}}$, $p_{\mathrm{ins}}$ and $p_{\mathrm{del}}$, which are tuned. Substitutions and deletions are disabled on empty strings, and insertions on strings of maximum length. A mutation applies $K$ edits one after another (Algorithm~\ref{alg:mutation}), and Section~\ref{sec:algorithms} states how each algorithm sets $K$.

\begin{algorithm}[!t]
\caption{Mutation of a genome with $K$ edits.}
\label{alg:mutation}
\begin{algorithmic}[1]
\Require genome $(s^{(1)},\dots,s^{(d)})$ of strings over $\Zb$, number of edits $K$, weights $p_{\mathrm{sub}},p_{\mathrm{ins}},p_{\mathrm{del}}>0$, substitution rule, maximum length $k_{\max}$
\Ensure the mutated genome
\For{$K$ times}
  \State choose a variable $j\in\{1,\dots,d\}$ uniformly at random; $s\gets s^{(j)}$; $k\gets|s|$
  \State $(w_{\mathrm{sub}},w_{\mathrm{ins}},w_{\mathrm{del}})\gets(p_{\mathrm{sub}},p_{\mathrm{ins}},p_{\mathrm{del}})$
  \If{$k=0$} $w_{\mathrm{sub}}\gets0$; $w_{\mathrm{del}}\gets0$ \EndIf
  \If{$k=k_{\max}$} $w_{\mathrm{ins}}\gets0$ \EndIf
  \State choose an operation with probabilities proportional to $(w_{\mathrm{sub}},w_{\mathrm{ins}},w_{\mathrm{del}})$
  \If{the operation is a substitution}
    \State choose a position $i\in\{0,\dots,k-1\}$ uniformly at random
    \State any-digit rule: $s_i\gets(s_i+\delta)\bmod b$ with $\delta$ uniform in $\{1,\dots,b-1\}$
    \State $\pm1$ rule: $s_i\gets(s_i+\delta)\bmod b$ with $\delta$ uniform in $\{-1,1\}$
  \ElsIf{the operation is an insertion}
    \State insert a uniform random digit of $\Zb$ at one of the $k+1$ places of $s$, chosen uniformly
  \Else
    \State remove a digit of $s$ chosen uniformly at random
  \EndIf
  \State $s^{(j)}\gets s$
\EndFor
\State \Return $(s^{(1)},\dots,s^{(d)})$
\end{algorithmic}
\end{algorithm}

For $b>2$, a substitution follows one of two rules. Under the \emph{any-digit} rule, the new digit can be any other digit. Under the \emph{$\pm1$} rule, it is the next or the previous digit modulo $b$. For $b=2$ the two rules coincide, because a substitution can only flip the bit. Inside a block, consecutive codewords differ in one digit by one modulo $b$, so both rules contain every unit step of the phenotype. Every pair of consecutive integers is one edit apart, and the operators can therefore reach any value by a path of unit phenotypic steps.

The two kinds of edits play different roles. A substitution keeps the length of the string, so it refines the value inside its current block. An insertion or a deletion moves the value to the next larger or smaller block, so it changes its order of magnitude. An EA can thus change the magnitude of a variable by one edit, and refine it by further edits, in any order. The weights $p_{\mathrm{ins}}$ and $p_{\mathrm{del}}$ control how the magnitude tends to drift, and $p_{\mathrm{sub}}$ controls the effort spent on refinement.

\subsection{Crossover}

Crossover is uniform and gene-wise (Algorithm~\ref{alg:crossover}). For each variable, the child takes the length of one parent chosen at random. The digit positions of the two parents are aligned at the least significant end, and the child inherits each position from either parent with equal probability. A position that is present in only one parent is copied from that parent. The alignment at the least significant end pairs digits that act at the same scale. Because $\Vb$ is complete, the child is always a valid genome and needs no repair.

\begin{algorithm}[!t]
\caption{Crossover of two parents for one variable.}
\label{alg:crossover}
\begin{algorithmic}[1]
\Require strings $s$ and $t$ of the same variable in the two parents
\Ensure the string $c$ of the child
\State $k\gets|s|$ or $k\gets|t|$, with probability $1/2$ each
\For{$i=0$ \textbf{to} $k-1$} \Comment{position 0 is the least significant digit}
  \If{$i<|s|$ \textbf{and} $i<|t|$}
    \State $c_i\gets s_i$ or $c_i\gets t_i$, with probability $1/2$ each
  \ElsIf{$i<|s|$}
    \State $c_i\gets s_i$
  \Else
    \State $c_i\gets t_i$
  \EndIf
\EndFor
\State \Return $c_{k-1}\dots c_0$
\end{algorithmic}
\end{algorithm}

\section{The base as a tuned parameter}
\label{sec:base}

The definition of $\Vb$ and its properties hold for every base, but the geometry of the search space depends on it. A larger base shortens the strings by a factor of about $\log_2 b$. In exchange, each digit position covers a factor of $b$ in scale instead of 2, so the grid of substitution steps is coarser. A change of length also makes a larger jump, because the values of block $k+1$ are on average about $b$ times those of block $k$.

A variable of 48 bits illustrates both effects. With $b=2$ it has 47 digits, and one more digit multiplies the average value of the block by about 2. With $b=16$ it has only 12 digits, but one more digit multiplies this average by about 16. Fewer digits mean that fewer edits separate two values of very different magnitude, whereas a small base offers more intermediate scales.

The best trade-off depends on the algorithm and on the problem, so we treat the base as a parameter. An automatic configurator, such as irace~\cite{lopezibanez2016irace}, chooses the base and the substitution rule together with the operator weights and the parameters of the algorithm. We use the candidates $b\in\{2,4,8,16,32\}$. They are powers of two, so that every digit carries a whole number of bits. The substitution rule is a conditional parameter, which is active only for $b>2$.

\section{Use in evolutionary algorithms}
\label{sec:algorithms}

$\Vb$ only replaces the representation, so it can be used in any EA whose operators act on strings. We describe its use in three algorithms. All of them use the mutation and the crossover of Section~\ref{sec:operators}, and Table~\ref{tab:params} lists their parameters. We consider the minimisation of a function $f:\N^d\to\mathbb{R}$.

\paragraph{Initialisation} The magnitude of the solution is unknown, so the search starts from small values and lets the strings grow. The initial value of each variable is drawn log-uniformly in $\{0,\dots,254\}$, as $\lfloor2^{8u}\rfloor-1$ with $u$ uniform in $[0,1)$, and is then encoded with Algorithm~\ref{alg:vbenc}.

\paragraph{(1+1) EA} The algorithm keeps one parent. In each iteration, the offspring is a copy of the parent that receives $K=1+\mathrm{Poisson}(\lambda)$ edits. It replaces the parent if it is not worse.

\paragraph{Fast (1+1) EA} The fast (1+1)~EA works as the (1+1)~EA, but the number of edits $K$ follows a discretised power law. This idea comes from the fast genetic algorithm of Doerr et al.~\cite{doerr2017fast}, who draw the mutation rate of a bit string from a power law. Our law is $P(K=k)\propto k^{1-\beta}-(k+1)^{1-\beta}$ on $\{1,\dots,\max(1,\lfloor(L+d)/2\rfloor)\}$, which decays as $k^{-\beta}$. Here $L$ is the total length of the genome of the parent, so the largest number of edits adapts to the current length of the strings. The term $d$ allows several edits also when most strings are empty.

\paragraph{$(\mu+\lambda)$ genetic algorithm} Parents are selected by tournaments of size $t$, and each generation produces $\lambda_{\mathrm{off}}$ offspring. With probability $p_c$, an offspring is the crossover of two parents followed by $\mathrm{Poisson}(\lambda)$ edits. Otherwise, it is a copy of one parent followed by $1+\mathrm{Poisson}(\lambda)$ edits. The next population consists of the $\mu$ best of parents and offspring, and ties favour offspring.

\begin{table}[!t]
\centering
\caption{Parameters of the method, with the ranges that we give to the automatic configurator. The first five parameters belong to $\Vb$ and its operators and are used in every algorithm.}
\label{tab:params}
\small
\begin{tabular}{@{}llll@{}}
\toprule
Parameter & Meaning & Used in & Range \\
\midrule
$b$ & base & all & $\{2,4,8,16,32\}$ \\
rule & substitution rule, only for $b>2$ & all & any-digit, $\pm1$ \\
$p_{\mathrm{sub}}$ & weight of the substitutions & all & $[0,1]$ \\
$p_{\mathrm{ins}}$ & weight of the insertions & all & $[0,1]$ \\
$p_{\mathrm{del}}$ & weight of the deletions & all & $[0,1]$ \\
\midrule
$\lambda$ & Poisson mean of the number of edits & (1+1) EA, genetic algorithm & $[0,3]$ \\
$\beta$ & exponent of the power law & fast (1+1) EA & $[1.1,3]$ \\
$\mu$ & population size & genetic algorithm & $\{5,\dots,200\}$ \\
$\lambda_{\mathrm{off}}$ & number of offspring per generation & genetic algorithm & $\{1,\dots,200\}$ \\
$p_c$ & crossover probability & genetic algorithm & $[0,1]$ \\
$t$ & tournament size & genetic algorithm & $\{2,\dots,5\}$ \\
\bottomrule
\end{tabular}
\end{table}

\section{Conclusions}
\label{sec:conclusions}

We have proposed $\Vb$, a variable-length Gray encoding of the natural numbers in base $b$, as a genotype for evolutionary algorithms. $\Vb$ is a bijection between the natural numbers and all finite digit strings in which consecutive integers are one edit apart, also across changes of length. It needs no range, every string is a valid genotype, and the length of each variable adapts to its value. We have described its encoding and decoding algorithms, the edit mutation and the crossover that act on its strings, the choice of the base by automatic tuning and its use in three evolutionary algorithms.

The method is intended for problems in which natural-number variables are part of a larger binary or discrete genome, or in which the operators of an existing EA must be reused, and the range of the variables is not known. Possible extensions are operators that adapt to correlations between variables, signed integers and mixed-integer problems.

\section*{Acknowledgments}
This work is partially supported by the Autonomous Government of Andalusia (Spain) under project UMA20-FEDERJA-108, project name Detection, characterization and prognosis value of the non-obstructive coronary disease with deep learning, and also by the Ministry of Science and Innovation of Spain, grant number PID2022-136764OA-I00, project name Automated Detection of Non Lesional Focal Epilepsy by Probabilistic Diffusion Deep Neural Models. It includes funds from the European Regional Development Fund (ERDF). It is also partially supported by the University of M\'alaga (Spain) under grants B1-2021\_20, project name Detection of coronary stenosis using deep learning applied to coronary angiography; B4-2022, project name Intelligent Clinical Decision Support System for Non-Obstructive Coronary Artery Disease in Coronarographies; B1-2022\_14, project name Detecci\'on de trayectorias an\'omalas de veh\'iculos en c\'amaras de tr\'afico; and, by the Fundaci\'on Unicaja under project PUNI-003\_2023, project name Intelligent System to Help the Clinical Diagnosis of Non-Obstructive Coronary Artery Disease in Coronary Angiography. The authors gratefully acknowledge the support of NVIDIA Corporation with the donation of an RTX A6000 GPU with 48Gb. The authors also thankfully acknowledge the grant of the Universidad de M\'alaga and the Instituto de Investigaci\'on Biom\'edica de M\'alaga y Plataforma en Nanomedicina-IBIMA Plataforma BIONAND.

\section*{Declaration of generative AI and AI-assisted technologies}
During the preparation of this work the authors used Claude (Anthropic) in order to draft the manuscript text and to assist with the code of the method. After using this tool, the authors reviewed and edited the content as needed and take full responsibility for the content of this preprint.

\bibliographystyle{IEEEtran}
\bibliography{references}

@inproceedings{caruana1988,
  author    = {Caruana, Richard A. and Schaffer, J. David},
  title     = {Representation and hidden bias: {G}ray vs. binary coding for genetic algorithms},
  booktitle = {Proceedings of the Fifth International Conference on Machine Learning},
  pages     = {153--161},
  publisher = {Morgan Kaufmann},
  year      = {1988},
  doi       = {10.1016/B978-0-934613-64-4.50021-9}
}

@article{chakraborty2003,
  author  = {Chakraborty, Uday K. and Janikow, Cezary Z.},
  title   = {An analysis of {G}ray versus binary encoding in genetic search},
  journal = {Information Sciences},
  volume  = {156},
  number  = {3--4},
  pages   = {253--269},
  year    = {2003},
  doi     = {10.1016/S0020-0255(03)00178-6}
}

@inproceedings{doerr2017fast,
  author    = {Doerr, Benjamin and Le, Huu Phuoc and Makhmara, R{\'e}gis and Nguyen, Ta Duy},
  title     = {Fast genetic algorithms},
  booktitle = {Proceedings of the Genetic and Evolutionary Computation Conference (GECCO 2017)},
  pages     = {777--784},
  publisher = {ACM},
  year      = {2017},
  doi       = {10.1145/3071178.3071301}
}

@article{doerr2018multivalued,
  author  = {Doerr, Benjamin and Doerr, Carola and K{\"o}tzing, Timo},
  title   = {Static and self-adjusting mutation strengths for multi-valued decision variables},
  journal = {Algorithmica},
  volume  = {80},
  number  = {5},
  pages   = {1732--1768},
  year    = {2018},
  doi     = {10.1007/s00453-017-0341-1}
}

@inproceedings{doerr2025unbounded,
  author    = {Doerr, Benjamin and Krejca, Martin S. and Rudolph, G{\"u}nter},
  title     = {Runtime analysis for multi-objective evolutionary algorithms in unbounded integer spaces},
  booktitle = {Proceedings of the AAAI Conference on Artificial Intelligence},
  volume    = {39},
  number    = {25},
  pages     = {26955--26963},
  year      = {2025},
  doi       = {10.1609/aaai.v39i25.34901}
}

@article{elias1975,
  author  = {Elias, Peter},
  title   = {Universal codeword sets and representations of the integers},
  journal = {IEEE Transactions on Information Theory},
  volume  = {21},
  number  = {2},
  pages   = {194--203},
  year    = {1975},
  doi     = {10.1109/TIT.1975.1055349}
}

@article{golomb1966,
  author  = {Golomb, Solomon W.},
  title   = {Run-length encodings},
  journal = {IEEE Transactions on Information Theory},
  volume  = {12},
  number  = {3},
  pages   = {399--401},
  year    = {1966},
  doi     = {10.1109/TIT.1966.1053907}
}

@inproceedings{hamano2022,
  author    = {Hamano, Ryoki and Saito, Shota and Nomura, Masahiro and Shirakawa, Shinichi},
  title     = {{CMA-ES} with margin: lower-bounding marginal probability for mixed-integer black-box optimization},
  booktitle = {Proceedings of the Genetic and Evolutionary Computation Conference (GECCO 2022)},
  pages     = {639--647},
  publisher = {ACM},
  year      = {2022},
  doi       = {10.1145/3512290.3528827}
}

@techreport{hansen2011mixed,
  author      = {Hansen, Nikolaus},
  title       = {A {CMA-ES} for mixed-integer nonlinear optimization},
  institution = {INRIA},
  type        = {Research Report},
  number      = {RR-7751},
  year        = {2011},
  url         = {https://hal.inria.fr/inria-00629689}
}

@book{knuth2011,
  author    = {Knuth, Donald E.},
  title     = {The Art of Computer Programming, Volume 4A: Combinatorial Algorithms, Part 1},
  publisher = {Addison-Wesley},
  address   = {Upper Saddle River, NJ},
  year      = {2011}
}

@article{levenshtein1966,
  author  = {Levenshtein, Vladimir I.},
  title   = {Binary codes capable of correcting deletions, insertions, and reversals},
  journal = {Soviet Physics Doklady},
  volume  = {10},
  number  = {8},
  pages   = {707--710},
  year    = {1966}
}

@article{lopezibanez2016irace,
  author  = {L{\'o}pez-Ib{\'a}{\~n}ez, Manuel and Dubois-Lacoste, J{\'e}r{\'e}mie and P{\'e}rez C{\'a}ceres, Leslie and Birattari, Mauro and St{\"u}tzle, Thomas},
  title   = {The irace package: iterated racing for automatic algorithm configuration},
  journal = {Operations Research Perspectives},
  volume  = {3},
  pages   = {43--58},
  year    = {2016},
  doi     = {10.1016/j.orp.2016.09.002}
}

@article{lopezrubio2026vlgray,
  author  = {L{\'o}pez-Rubio, Ezequiel},
  title   = {Variable-length {G}ray codes for the natural numbers},
  journal = {arXiv preprint arXiv:2607.16088},
  year    = {2026},
  doi     = {10.48550/arXiv.2607.16088}
}

@article{panfilov2013,
  author  = {Panfilov, I. A. and Bazanova, E. P. and Sopov, E. A.},
  title   = {Investigation of the genetic algorithm with an alternative representation of solutions},
  journal = {Vestnik SibGAU (Siberian Aerospace Journal)},
  volume  = {14},
  number  = {4},
  pages   = {68--71},
  year    = {2013},
  note    = {In Russian},
  url     = {https://journals.eco-vector.com/2712-8970/article/view/503681}
}

@techreport{rice1979,
  author      = {Rice, Robert F.},
  title       = {Some practical universal noiseless coding techniques},
  institution = {Jet Propulsion Laboratory},
  number      = {JPL Publication 79-22},
  address     = {Pasadena, CA},
  year        = {1979},
  url         = {https://ntrs.nasa.gov/citations/19790014634}
}

@book{rothlauf2006,
  author    = {Rothlauf, Franz},
  title     = {Representations for Genetic and Evolutionary Algorithms},
  edition   = {2nd},
  publisher = {Springer},
  address   = {Berlin},
  year      = {2006},
  doi       = {10.1007/3-540-32444-5}
}

@article{rowe2004,
  author  = {Rowe, Jonathan E. and Whitley, Darrell and Barbulescu, Laura and Watson, Jean-Paul},
  title   = {Properties of {G}ray and binary representations},
  journal = {Evolutionary Computation},
  volume  = {12},
  number  = {1},
  pages   = {47--76},
  year    = {2004},
  doi     = {10.1162/evco.2004.12.1.47}
}

@inproceedings{rudolph1994,
  author    = {Rudolph, G{\"u}nter},
  title     = {An evolutionary algorithm for integer programming},
  booktitle = {Parallel Problem Solving from Nature -- PPSN III},
  series    = {Lecture Notes in Computer Science},
  volume    = {866},
  pages     = {139--148},
  publisher = {Springer},
  year      = {1994},
  doi       = {10.1007/3-540-58484-6_258}
}

@article{savage1997,
  author  = {Savage, Carla},
  title   = {A survey of combinatorial {G}ray codes},
  journal = {SIAM Review},
  volume  = {39},
  number  = {4},
  pages   = {605--629},
  year    = {1997},
  doi     = {10.1137/S0036144595295272}
}

@inproceedings{whitley1999,
  author    = {Whitley, Darrell},
  title     = {A free lunch proof for {G}ray versus binary encodings},
  booktitle = {Proceedings of the Genetic and Evolutionary Computation Conference (GECCO 1999)},
  pages     = {726--733},
  publisher = {Morgan Kaufmann},
  year      = {1999}
}

\end{document}